\documentclass[10pt,twocolumn,letterpaper]{article}

\usepackage[pagenumbers]{cvpr} 

\definecolor{cvprblue}{rgb}{0.21,0.49,0.74}
\usepackage[pagebackref,breaklinks,colorlinks,allcolors=cvprblue]{hyperref}

\usepackage{kotex}
\usepackage{tabularray}
\usepackage{threeparttable}

\title{Seeing Rooms as Lines: Online Floorplan Reconstruction\\from Unposed RGB Streams}

\author{
Seunghan Paek \quad 
Sung Rok Kwon \quad 
Juyong Jeong \quad 
Jong-Il Park\thanks{Corresponding author.}\\
Hanyang University\\
{\tt\small {\{hameli, ksr9458, tap47492, jipark\}}@hanyang.ac.kr}
}

\begin{document}
\maketitle
\begin{abstract}
Online multi-room layout reconstruction from sequential monocular RGB observations is challenging due to incomplete structural evidence, camera pose errors, and inconsistent depth scales.
We propose a floorplan-centric framework that incrementally constructs a global vector floorplan without pre-estimated camera poses.
Learned structural lines provide bearing constraints toward architectural landmarks, while depth-derived wall observations constrain wall orientation and position in a shared gravity-aligned 2D representation.
These complementary observations are jointly optimized to refine global wall geometry, camera poses, and frame-wise depth scales.
For incremental reconstruction, uncertainty-guided optimization selectively updates immature walls and their observing camera poses while keeping mature wall orientations and offsets fixed during regular updates.
Wall merges or newly introduced loop constraints trigger broader optimization with adaptive expansion.
After processing the complete sequence, a final global optimization refines the floorplan, while both online and final maps are retained.
Connected multi-room layouts are recovered from the reconstructed floorplan.
Using per-room ground-truth heights for 3D evaluation, our method achieves 3D IoUs of 85.7\% and 61.8\%, with Chamfer distances of 0.276\,m and 0.49\,m, on ASE and ScanNet++, respectively.
\end{abstract}  
\section{Introduction}
\label{section:intro}

Recent advances in image-based 3D reconstruction~\cite{wang_vggt_2025,kerbl_3d_2023} have enabled increasingly detailed reconstruction of indoor environments.
However, applications requiring spatial understanding often benefit from explicit architectural representations rather than dense geometry or photorealistic appearance.
Room layout estimation addresses this need by recovering room boundaries and spatial relationships.

Existing approaches estimate room layouts from single-view images~\cite{ibrahem_st-roomnet_2023,lee_ulayout_2025}, panoramas~\cite{sun_horizonnet_2019}, and multi-view observations.
Recent methods reconstruct structured scenes from egocentric video~\cite{avetisyan_scenescript_2024}, estimate room geometry from unposed sparse views~\cite{huang_plane-dust3r_2025}, or optimize multi-room layouts from posed images~\cite{hanning_polylayout_2026}.
Joint camera pose and floorplan refinement has also been explored using panoramic observations~\cite{li_badgr_2025}.
Despite these advances, reconstructing globally consistent room layouts from sequential perspective RGB observations remains challenging.
Individual views provide incomplete structural evidence due to limited fields of view and occlusions, while accumulated observations may suffer from camera pose errors and inconsistent monocular depth scales.

To address these challenges, we propose a floorplan-centric framework for online multi-room layout reconstruction from sequential monocular RGB observations.
Our key idea is to represent structural observations in a shared gravity-aligned 2D floorplan, where vertical walls are modeled as lines and structural lines provide bearing constraints toward landmarks.
This representation provides a common space for associating structural observations across viewpoints while enabling low-dimensional structural optimization.

We combine learned structural line proposals with depth-derived wall observations to jointly refine global wall geometry, camera poses, and frame-wise depth scales.
Structural integration associates and merges wall observations across frames, while uncertainty-guided optimization selectively refines immature walls and their observing camera poses.
During regular updates, mature wall geometry remains fixed, whereas wall merges or new loop constraints trigger broader optimization with adaptive expansion.
This enables incremental updates to the global floorplan, followed by final global optimization after processing the complete sequence to recover connected multi-room layouts.

Experiments on ASE and ScanNet++ demonstrate the feasibility of reconstructing global floorplans from sequential RGB observations without pre-estimated camera poses.
Ablation studies further show that final global optimization and structural re-linking contribute to geometric accuracy and structural completeness.

Our main contributions are summarized as follows:
\begin{itemize}
    \item We introduce floorplan-level structural optimization that jointly refines wall geometry, camera poses, and frame-wise depth scales using wall and bearing constraints.
    \item We develop incremental structural integration and uncertainty-guided optimization, combining selective updates with event-triggered expansion to maintain a global vector floorplan.
    \item We present an online framework for reconstructing multi-room layouts from sequential monocular RGB without pre-estimated camera poses, evaluated on ASE and ScanNet++.
\end{itemize}

\section{Related Work}
\label{sec:related_work}

\subsection{Room Layout Estimation}
\label{subsec:room_layout_research}

Early room layout estimation methods recovered structural geometry from single perspective images, including corner-based prediction~\cite{lee_roomnet_2017} and non-cuboid layout estimation~\cite{yang_learning_2022}.
More recent approaches extended layout estimation to different image projections~\cite{lee_ulayout_2025}.
However, the limited field of view and occlusions in individual perspective images leave substantial portions of indoor structures unobserved, making it difficult to recover complete room layouts from a single view.

Panorama-based approaches alleviate limited visual coverage by exploiting wider fields of view.
HorizonNet~\cite{sun_horizonnet_2019} estimated room boundaries using a compact 1D representation, while NadirFloorNet~\cite{pintore_nadirfloornet_2025} reconstructed multi-room floorplans from registered panoramas.
BADGR~\cite{li_badgr_2025} further jointly refined camera poses and floorplan layouts through diffusion-based bundle adjustment.
Although these methods demonstrate the benefits of broader visual coverage and multi-view geometric consistency, they primarily operate on panoramic observations rather than conventional perspective RGB sequences.

Recent studies have investigated structural reconstruction from perspective multi-view images and video.
SceneScript~\cite{avetisyan_scenescript_2024} generates structured scene representations from egocentric video, while Plane-DUSt3R~\cite{huang_plane-dust3r_2025} estimates structural planes from unposed sparse views.
PixCuboid~\cite{hanning_pixcuboid_2025} leverages multi-view featuremetric alignment, and PolyLayout~\cite{hanning_polylayout_2026} jointly optimizes multi-room layouts by exploiting shared structural properties.
These methods demonstrate the importance of integrating observations across viewpoints, but address different input settings and structural representations.
Our work focuses on incrementally accumulating structural evidence from sequential perspective RGB images into a persistent vector floorplan, where camera poses and global wall geometry are jointly refined.

\subsection{Floorplan-based Scene Understanding}
\label{subsec:fp_research}

Floorplans provide compact and explicit representations of architectural geometry.
Raster-To-Vector~\cite{liu_raster--vector_2017} converted existing raster floorplans into vector representations, while other approaches reconstructed structured geometry from visual or geometric observations.
Floor-SP~\cite{chen_floor-sp_2019} employed room-wise optimization on RGB-D scans, whereas HEAT~\cite{chen_heat_2022} modeled structural relationships between edges and junctions.
RoomFormer~\cite{yue_connecting_2023} directly predicted room polygons, and CAGE~\cite{liu_cage_2025} improved structural consistency through edge continuity.
These approaches demonstrate the value of explicit geometric relationships for floorplan reconstruction, motivating our use of a shared 2D structural representation for integrating observations across views.

Floorplans have also been used as reference maps for camera localization.
F3Loc~\cite{chen_f3loc_2024} combined visual observations with temporal filtering, while GALoc~\cite{han_galoc_2026} exploited gravity-aligned wireframes for monocular floorplan localization.
Unlike localization methods that assume an existing floorplan, our framework incrementally constructs the floorplan from RGB observations and jointly optimizes its structural geometry and camera poses.

\section{Method}
\label{sec:method}

\begin{figure*}
    \centering
    \includegraphics[width=\linewidth]{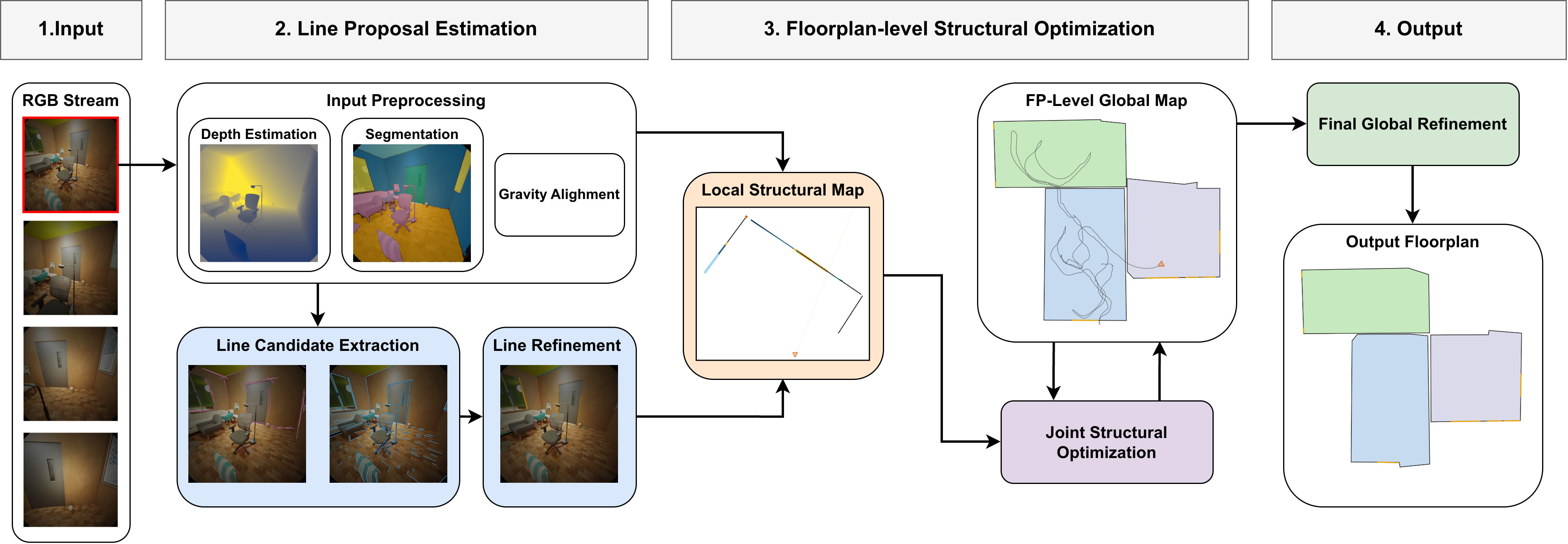}
    
\caption{Overview of the proposed online multi-room layout reconstruction framework. Given a sequential RGB stream, depth, semantic segmentation, and structural line observations are estimated to construct a local structural map. These observations are incrementally integrated into a global floorplan through floorplan-level structural optimization, jointly refining camera poses and wall geometry. After processing the complete sequence, final global refinement produces the reconstructed vector floorplan.}

    \label{fig:system_overview}
\end{figure*}

We propose a floorplan-centric framework for incremental multi-room layout reconstruction from monocular RGB sequences (\cref{fig:system_overview}).
Our framework establishes a gravity-aligned 2D representation (\cref{subsec:problem_setup}), extracts structural lines (\cref{subsec:line_network}), and integrates them with depth-derived wall observations and camera motion through floorplan-level structural optimization (\cref{subsec:st_optimization}).
The optimized vector floorplan is subsequently used to recover the room layout.

\subsection{Problem Formulation}
\label{subsec:problem_setup}

Given a monocular RGB sequence with known camera intrinsics, our goal is to recover wall geometry, room regions, and spatial connectivity.
For each image $I$, pretrained methods provide depth $D$~\cite{wang_moge-2_2025}, semantic masks $S$~\cite{carion_sam_2026}, and an initial gravity direction~\cite{veicht_geocalib_2024}.
The gravity estimate is refined using structural and temporal cues, while feature matching~\cite{DeTone_2018_CVPR_Workshops,lindenberger_lightglue_2023} and estimated depth provide relative camera pose constraints.

To integrate structural observations across views, we project depth-derived 3D points into a gravity-aligned top-view representation.
For a pixel $\mathbf{u}$, its local top-view coordinate $\mathbf{q}$ and global floorplan coordinate $\mathbf{x}$ are
\begin{equation}
\begin{aligned}
    \mathbf{q} &= \Pi_{xy}\bigl(\mathbf{R}_g D(\mathbf{u})\mathbf{K}^{-1}\tilde{\mathbf{u}}\bigr),\\
    \mathbf{x} &= s\mathbf{R}\mathbf{q}+\mathbf{t},
\end{aligned}
\label{eq:topview_projection}
\end{equation}
where $\tilde{\mathbf{u}}$ is the homogeneous pixel coordinate, $\mathbf{R}_g$ is the gravity alignment rotation, and $\Pi_{xy}$ extracts the horizontal components.
Here, $s$, $\mathbf{R}$, and $\mathbf{t}$ denote the frame-wise depth scale, planar rotation, and translation, respectively.
In this representation, vertical wall surfaces become 2D lines, while vertical structural lines provide bearing observations for subsequent floorplan-level optimization.

\subsection{Line Proposal Estimation}
\label{subsec:line_network}

Line Proposal Estimation extracts structural lines from individual images.
Since conventional line detectors also respond to non-structural elements such as furniture, we complement line candidates from DeepLSD~\cite{pautrat_deeplsd_2023} with a learned dense proposal network.
Using pretrained visual features~\cite{oquab2023dinov2} together with depth, semantic, and initial gravity cues, the proposal network predicts class-specific line-center heatmaps and endpoint offsets.

After combining the candidate sets and suppressing duplicates, a separate refinement network classifies each line and corrects its endpoints.
Features sampled along and on both sides of each candidate provide geometric and semantic context for predicting five classes: background, wall-wall, wall-floor, wall-ceiling, and opening.
The refined candidates are further validated using confidence and gravity consistency.
The overall process is summarized as $\hat{\mathcal{L}}=f(\mathcal{L}_{\mathrm{D}},\mathcal{L}_{\mathrm{P}})$, where $\mathcal{L}_{\mathrm{D}}$ and $\mathcal{L}_{\mathrm{P}}$ denote the DeepLSD and learned proposal sets, respectively.

The resulting lines contribute different structural cues to floorplan-level optimization (\cref{subsec:st_optimization}).
Vertical wall-wall and opening boundaries provide bearing observations, whereas wall-floor and wall-ceiling boundaries guide the estimation and grouping of depth-derived wall fragments.

\subsection{Floorplan-level Structural Optimization}
\label{subsec:st_optimization}

\begin{figure*}
    \centering
    \includegraphics[width=\linewidth]{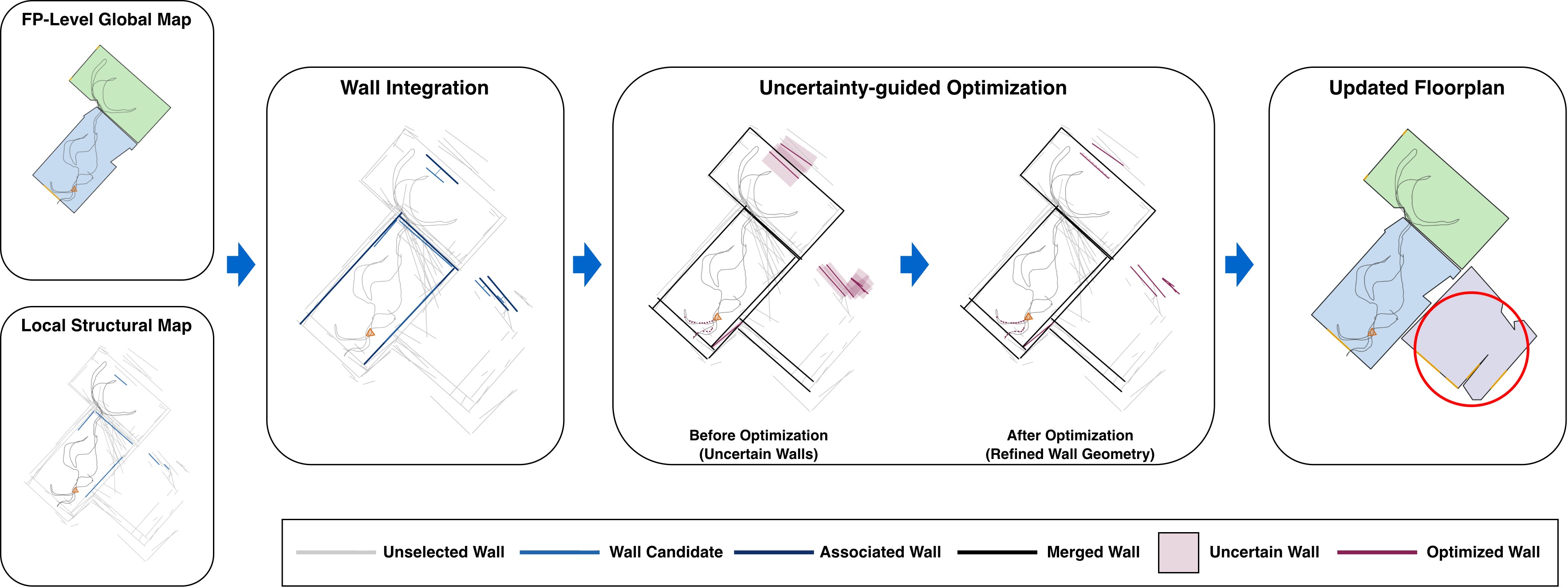}
    \caption{Overview of floorplan-level structural integration and uncertainty-guided optimization. Local wall candidates are associated with existing global walls and integrated into the floorplan. Based on wall uncertainty, selected wall parameters and associated camera poses are jointly optimized while mature wall geometry is fixed during regular updates. The refined geometry incrementally updates the global floorplan, with the red circle highlighting a newly reconstructed room region.} 
    \label{fig:structural_optimization}
\end{figure*}

Floorplan-level Structural Optimization integrates frame-wise structural observations into a shared 2D vector floorplan.
Vertical wall surfaces are identified using semantic wall regions and depth-derived surface normals, then projected into a gravity-aligned top-view representation to obtain 2D wall fragments.
Each fragment encodes wall orientation, position, and observed extent.

Meanwhile, vertical structural lines provide bearing observations toward corners and opening-related landmarks, complemented by corner bearings derived from intersections of depth-based wall fragments.
These bearings constrain direction without specifying distance, while horizontal structural lines support grouping depth fragments belonging to the same wall surface.
Together with relative camera pose constraints, these observations are associated with the global floorplan (\cref{subsubsec:integration}) and jointly refined through uncertainty-guided incremental optimization of camera poses, frame-wise depth scales, and wall geometry (\cref{subsubsec:optimization}).
The structural integration and optimization process is illustrated in \cref{fig:structural_optimization}.

\subsubsection{Structural Integration}
\label{subsubsec:integration}

Structural Integration associates frame-wise structural observations with the global floorplan and consolidates redundant structures. Local wall fragments are first transformed into the global coordinate system using camera poses predicted from relative motion constraints. Wall correspondences are established based on geometric consistency in orientation, perpendicular distance, and observed intervals. Each observation is assigned to the minimum-cost valid wall, while ambiguous associations are deferred.

Unmatched observations initialize provisional walls, with fragments belonging to the same line-guided group within a frame forming a single wall candidate. A provisional wall becomes active when supported by consistent observations from another frame, preventing single-view structures from influencing optimization. Active walls representing the same physical structure are further merged based on their geometric consistency and observed extents.

Finally, vertical line bearings are associated with structural locations in the global floorplan. Wall-wall lines are matched to corners defined by wall intersections, while opening-jamb lines are associated with wall-attached landmarks. Depth-derived vertical lines are assigned to either target type according to geometric consistency. These correspondences are established outside the optimization and remain fixed during each joint optimization step (\cref{subsubsec:optimization}).

\subsubsection{Joint Structural Optimization}
\label{subsubsec:optimization}

Given the correspondences established during Structural Integration, we jointly optimize camera poses and wall geometry at the floorplan level. Each frame $i$ is parameterized by its planar pose $(\theta_i,\mathbf{t}_i)$ and log-depth scale $\lambda_i$, while each global wall $j$ is represented by its normal orientation $\alpha_j$ and offset $d_j$. Wall-attached landmarks are parameterized by their tangential positions $u_k$, yielding the joint state $\mathcal{X}=\{(\theta_i,\mathbf{t}_i,\lambda_i)_i,(\alpha_j,d_j)_j,(u_k)_k\}$.

\paragraph{Structural Constraints.}
We first constrain the orientation and positional consistency between depth-derived wall observations and global walls. Each global wall satisfies $\mathbf{n}_j^\top\mathbf{x}=d_j$, where $\mathbf{n}_j=[\cos\alpha_j,\sin\alpha_j]^\top$. Given a local wall observation with center $\bar{\mathbf{q}}_{ij}$, its global position is $\mathbf{x}_{ij}=\mathbf{t}_i+s_i\mathbf{R}_i\bar{\mathbf{q}}_{ij}$, where $s_i=e^{\lambda_i}$ and $\mathbf{R}_i=\mathbf{R}(\theta_i)$. The wall residuals are defined as
\begin{equation}
\begin{aligned}
    r_{ij}^{\mathrm{dir}} &=
    \frac{\operatorname{wrap}(\alpha_j-\theta_i-\beta_{ij})}
    {\sigma_{ij}^{\mathrm{dir}}},\\
    r_{ij}^{\mathrm{off}} &=
    \frac{\mathbf{n}_j^\top\mathbf{x}_{ij}-d_j}
    {\sigma_{ij}^{\mathrm{off}}},
\end{aligned}
\label{eq:wall_residual}
\end{equation}
where $\beta_{ij}$ denotes the observed wall normal orientation.

Vertical structural lines further constrain bearings toward corners defined by wall intersections or landmarks located along walls. Let $\mathbf{v}_{ik}=\mathbf{R}_i^\top(\mathbf{p}_k-\mathbf{t}_i)$ denote the relative position of a structural target $\mathbf{p}_k$. The bearing residual is
\begin{equation}
    r_{ik}^{b} =
    \frac{\sqrt{w_{ik}}}{\sigma_b}
    \operatorname{wrap}\bigl(
    \angle(\mathbf{v}_{ik})-\phi_{ik}
    \bigr),
\label{eq:bearing_residual}
\end{equation}
where $\phi_{ik}$ is the observed bearing, $w_{ik}$ is its confidence weight, and $\angle(\cdot)$ denotes the direction of a 2D vector. Relative camera pose and frame-wise depth scale constraints are additionally incorporated to maintain consistency across frames.

\paragraph{Joint Optimization Objective.}
We formulate a robust nonlinear least-squares objective combining wall alignment, structural bearing, relative pose, and scale constraints:
\begin{equation}
    E(\mathcal{X};\mathcal{E}) =
    \sum_{e\in\mathcal{E}}\rho_e(\|r_e\|^2)
    +E_{\mathrm{prior}},
\label{eq:joint_objective}
\end{equation}
where $\mathcal{E}$ denotes the selected observation factors and $\rho_e$ is the corresponding robust loss. The prior term includes weak regularization of depth scales and dominant wall orientations under the Atlanta-world assumption~\cite{schindler_atlanta_2004}. The objective is minimized using IRLS with sparse Levenberg--Marquardt optimization~\cite{lourakis_sba_2009}.

\paragraph{Uncertainty-guided Incremental Optimization.}

As illustrated in \cref{fig:structural_optimization}, local wall observations are integrated into the global floorplan, where uncertain wall geometry is selectively refined to update the reconstructed layout.

To avoid optimizing all accumulated variables at every frame, we select optimization variables based on structural associations and posterior uncertainty. An active wall is considered mature when the posterior standard deviations of its orientation and offset fall below predefined thresholds. During regular updates, mature wall orientations and offsets are fixed, while the current frame and previous frames observing associated immature walls are jointly optimized.

Let $\mathcal{T}_k$ denote the walls touched by frame $k$, $\mathcal{M}_k$ the mature walls, and $\mathcal{O}(\cdot)$ the set of frames observing the given walls. For frames with wall observations, the initial set of free frames is
\begin{equation}
\mathcal{F}_k^{(0)} =
\begin{cases}
\{k\}\cup\mathcal{O}(\mathcal{T}_k), &
\text{merge or new loop},\\
\{k\}\cup\mathcal{O}(\mathcal{T}_k\setminus\mathcal{M}_k), &
\text{otherwise}.
\end{cases}
\label{eq:event_optimization}
\end{equation}
Boundary frames remain fixed to anchor the selected subproblem. When a wall merge is accepted or a new loop constraint is introduced, the associated wall variables are unfrozen and jointly optimized with the selected frames. If an optimized camera pose changes beyond its posterior rotational or translational uncertainty, the free set is expanded to include frames observing walls seen by that camera, and optimization continues from the updated state.

After processing the complete sequence, we perform a final global joint optimization over the accumulated floorplan and camera poses. Both the incrementally reconstructed online map and the final refined map are retained for evaluation.

Finally, room polygons and spatial connectivity are recovered from the optimized floorplan using wall geometry, free-space observations, and openings. 
For 3D evaluation, the recovered room polygons are extruded using per-room ground-truth heights, as detailed in \cref{subsec:metric}.

\section{Experimental Setup}
\label{sec:experiments}

All experiments are conducted on an NVIDIA RTX 4090 GPU.
Input RGB images are rectified to a $704\times704$ pinhole representation.
We use a frozen pretrained MoGe-2 ViT-L model for depth estimation~\cite{wang_moge-2_2025} and a prompt-based semantic segmentation model~\cite{carion_sam_2026}.
Seven text prompts, including wall, floor, ceiling, door, window, furniture, and object, are aggregated into seven semantic categories: wall, floor, ceiling, door, window, object, and unknown.

The dense line proposal and refinement networks are trained sequentially on Structured3D~\cite{zheng_structured3d_2020}.
We first train the proposal network and then train the refinement network using line candidates generated by the frozen proposal network and DeepLSD.
Both networks are trained for 10,000 steps using AdamW with a learning rate of $2\times10^{-4}$ and an effective batch size of 8.
The checkpoints are selected based on validation performance.
Additional training and implementation details are provided in the supplementary material.

\subsection{Datasets}
\label{subsec:datasets}

Following the multi-view room layout estimation (MVRL) benchmark introduced by PolyLayout~\cite{hanning_polylayout_2026}, we evaluate our method on Aria Synthetic Environments (ASE) and ScanNet++, representing synthetic and real-world indoor environments, respectively.
We adopt the 100 ASE test scenes and 80 ScanNet++ multi-room scenes with their ground-truth room layouts.
Unlike the predefined multi-view image sets used in the benchmark, our method processes temporally ordered RGB sequences.

\paragraph{Aria Synthetic Environments (ASE)~\cite{avetisyan_scenescript_2024}}
ASE provides synthetic indoor scenes with diverse room layouts and camera trajectories.
While the MVRL benchmark employs visibility-based image sampling, we process all RGB frames at 10 FPS to incrementally reconstruct the global floorplan.

\paragraph{ScanNet++~\cite{yeshwanth_scannet_2023}}
ScanNet++ provides RGB observations and 3D geometry captured in real-world indoor environments.
Unlike the selected DSLR image tuples used in the MVRL benchmark, we process iPhone RGB sequences sampled at 10 FPS for sequential camera tracking and floorplan reconstruction.

\subsection{Evaluation Protocol}
\label{subsec:metric}

We follow the MVRL evaluation protocol established by PolyLayout~\cite{hanning_polylayout_2026}, reporting 3D Intersection over Union (IoU), Chamfer distance, wall recall, room recall, depth RMSE, and normal recall at $10^\circ$.
The first four metrics measure geometric accuracy and structural completeness, while the remaining two evaluate pixel-wise agreement between rendered layouts and ground truth.

For comparison with prior methods, we group methods by their input observations and camera pose availability, and report their published results under the original benchmark settings.
While the original MVRL benchmark uses predefined multi-view image sets and known camera poses, our method estimates camera poses and reconstructs a global floorplan from sequential RGB observations.
We therefore use the same annotated scenes and evaluation metrics while explicitly distinguishing the different input settings.

We report the floorplan after final global optimization as our primary result and additionally evaluate the online map obtained before this refinement.
This comparison allows us to assess the effect of final global optimization on reconstruction accuracy.
The reconstructed floorplans are converted into per-room layouts and aligned to the reference coordinate system for evaluation.

For 3D evaluation, we extrude the reconstructed room polygons using per-room ground-truth heights to assess floorplan geometry independently of height estimation errors.

\section{Experimental Result}
\label{sec:result}

\subsection{Room Layout Estimation}
\label{subsec:result_room_layout}

\begin{table*}[ht]
\centering
\caption{Quantitative comparison of multi-room layout reconstruction on ASE and ScanNet++. Methods are grouped by input modality and camera pose availability. Our method processes sequential unposed RGB observations, and its results are reported after final global optimization using per-room ground-truth heights for 3D evaluation.}
\label{tab:quantitative_comparison}
\begin{threeparttable}
\begin{tblr}{
  column{4} = {c},
  column{5} = {c},
  column{6} = {c},
  column{7} = {c},
  column{8} = {c},
  column{9} = {c},
  cell{1}{4} = {c=2}{},
  cell{1}{6} = {c=2}{},
  cell{1}{8} = {c=2}{},
  cell{3}{1} = {r=6}{},
  cell{9}{1} = {r=6}{},
  hline{1,3,9,15} = {-}{},
  hline{2} = {4-9}{},
  hline{7,13} = {2-9}{},
}
          &              &                      & 3D             &                      & Recall          &                 & Pixel-wise         &                   \\
Dataset   & Method       & Input~               & IoU $\uparrow$ & Chamfer $\downarrow$ & Wall $\uparrow$ & Room $\uparrow$ & Depth $\downarrow$ & Normal $\uparrow$ \\
ASE       & SceneScript  & Point Cloud~\tnote{$\dagger$} & N/A            & 2.44 m               & 16.7            & 9.1             & 1.18 m             & 64.5              \\
          & RoomFormer~  & Point Cloud~\tnote{$\dagger$}& 13.8           & 2.37 m               & 5.0             & 0.5             & 1.75 m             & 67.8              \\
          & PixCuboid~   & Posed RGB            & 68.1           & 0.93 m               & 54.9            & 45.5            & 0.57 m             & 90.0              \\
          & PolyLayout~  & Posed RGB            & 94.3           & 0.12 m               & 89.0            & 79.0            & 0.09 m             & 98.2              \\
          & Plane-DUSt3R & Unposed RGB          & N/A            & 23.16 m              & 0.1             & 0.0             & 1.90 m             & 19.7              \\
          & Ours~\tnote{$\ddagger$}        & Unposed RGB          & \textbf{85.7}   & \textbf{0.276 m} & \textbf{57.9}             & \textbf{29.7}   & \textbf{0.482 m}    & \textbf{84.6}              \\
ScanNet++ & SceneScript  & Point Cloud~\tnote{$\dagger$} & N/A            & 1.80 m               & 11.9            & 0.3             & 0.80 m             & 55.8              \\
          & RoomFormer   & Point Cloud~\tnote{$\dagger$} & 10.3           & 1.61 m               & 3.4             & 0.0             & 0.98 m             & 48.6              \\
          & PixCuboid    & Posed RGB            & 78.8           & 0.36 m               & 58.9            & 26.1            & 0.26 m             & 87.8              \\
          & PolyLayout~  & Posed RGB            & 87.4           & 0.20 m               & 69.3            & 36.3            & 0.16 m             & 91.6              \\
          & Plane-DUSt3R & Unposed RGB          & N/A            & 16.82 m              & 0.2             & 0.0             & 1.06 m             & 18.2              \\
          & Ours~\tnote{$\ddagger$}         & Unposed RGB          & \textbf{61.8}           & \textbf{0.49 m}               & \textbf{36.0}            & \textbf{1.9}             & \textbf{0.472 m}            & \textbf{61.5}              
\end{tblr}

\begin{tablenotes}
    \footnotesize
    \item[$\dagger$] Point clouds generated using Dense COLMAP.
    \item[$\ddagger$] Per-room ground-truth heights are used for our 3D evaluation.
\end{tablenotes}
\end{threeparttable}
\end{table*}

\cref{tab:quantitative_comparison} presents quantitative results on ASE and ScanNet++, grouping methods by their input settings: point clouds, posed RGB, and unposed RGB.
We report published baseline results under their original settings, while our method estimates camera poses and reconstructs a global floorplan from sequential RGB observations.
Our results are obtained after final global optimization, using per-room ground-truth heights for 3D evaluation.

On ASE, our method achieves a 3D IoU of 85.7\% and a Chamfer distance of 0.276\,m, outperforming PixCuboid in geometric accuracy despite not requiring known camera poses.
However, room recall remain lower than that of posed RGB methods, indicating limitations in structural completeness.
Compared with Plane-DUSt3R, our method achieves better results across all commonly reported metrics on both datasets, although the input sampling settings differ.

On ScanNet++, our method achieves a 3D IoU of 61.8\% and a Chamfer distance of 0.49\,m, while room recall remains limited to 1.9\%.
This gap highlights the difficulty of recovering complete room structures in complex real-world environments.
Overall, the results demonstrate the feasibility of sequential RGB-based floorplan reconstruction without known camera poses, while revealing remaining challenges in room-level completeness.

\begin{figure*}[ht]
    \centering
        \includegraphics[width=\linewidth]{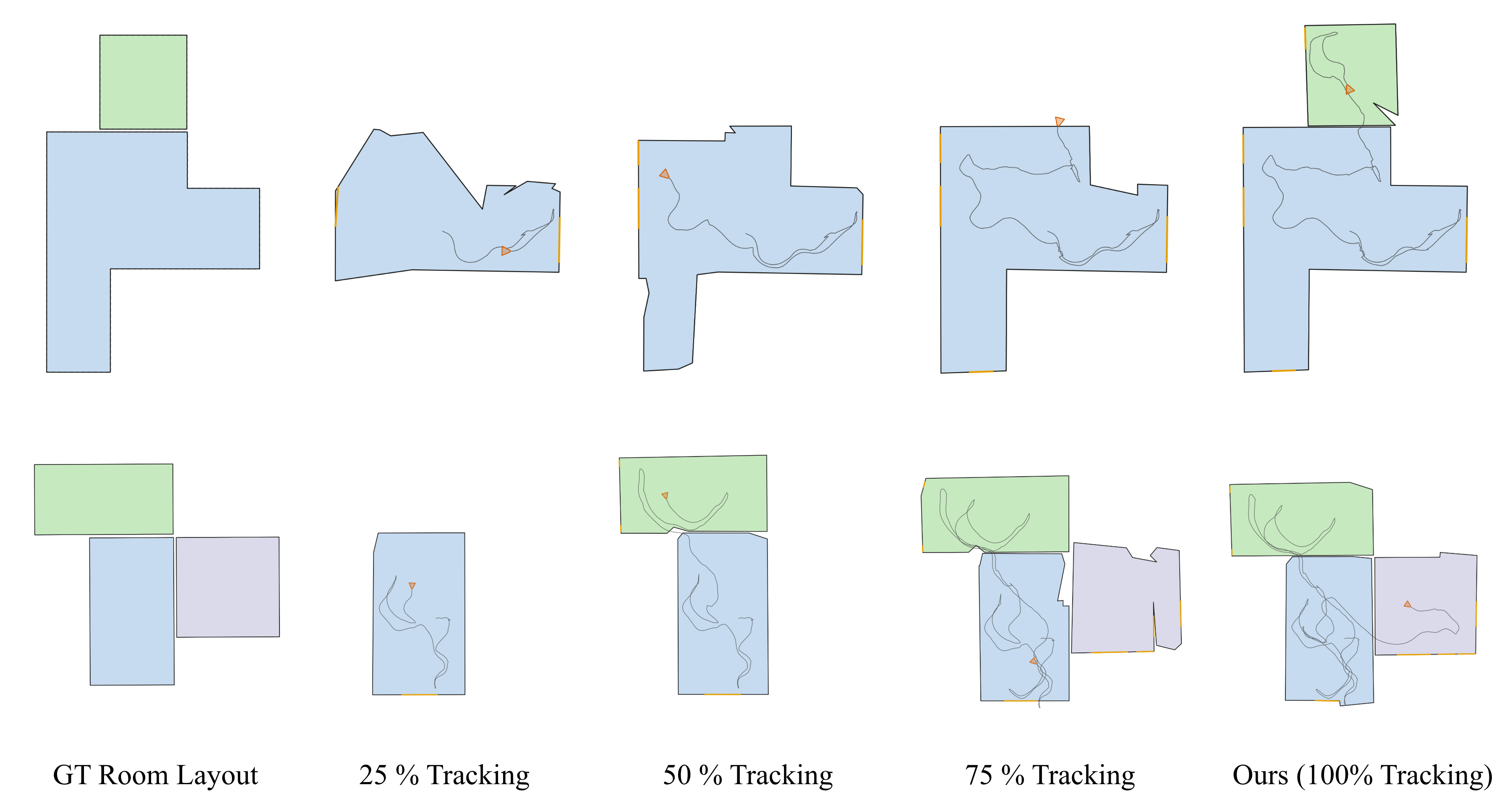}
\caption{Qualitative results of incremental room layout reconstruction on two indoor scenes. Ground-truth layouts are shown alongside reconstructions at 25\%, 50\%, 75\%, and 100\% tracking progress. As sequential observations accumulate, incomplete room geometry is progressively refined, and newly observed rooms are integrated into the global floorplan. Corresponding rooms are shown in matching colors.}
    \label{fig:qualitative_reconstruction}
\end{figure*}

\cref{fig:qualitative_reconstruction} illustrates the incremental reconstruction process on two indoor scenes.
At early stages, limited observations result in incomplete or inaccurate room geometry.
As tracking progresses, accumulated structural observations progressively refine wall geometry and incorporate newly observed rooms into the global floorplan.
These examples illustrate how our framework constructs multi-room layouts incrementally without requiring the complete scene to be captured in advance.

\subsection{Ablation on Structural Optimization}
\label{subsec:abl_st_optimize}

\begin{table*}[ht]
\centering
\caption{Ablation study of structural optimization on ASE and ScanNet++. We evaluate the effects of final global optimization, structural re-linking, and the bearing guard. Time/frame denotes the average processing time per frame. All 3D evaluations use per-room ground-truth heights.}
\label{tab:ablation_structural_optimization}
\begin{threeparttable}
\begin{tblr}{
  colspec = {l l c c c c c c c},
  column{3-9} = {c},
  cell{1}{3} = {c=2}{c},
  cell{1}{5} = {c=2}{c},
  cell{1}{7} = {c=2}{c},
  cell{3}{1} = {r=4}{},
  cell{7}{1} = {r=4}{},
  hline{1,3,7,11} = {-}{},
  hline{2} = {3-9}{},
}
          &                            & 3D              &                & Recall           &                 & Pixel-wise       &                  & Processing \\
Dataset   & Variant                    & IoU $\uparrow$  & Chamfer $\downarrow$ & Wall $\uparrow$ & Room $\uparrow$ & Depth $\downarrow$ & Normal $\uparrow$ & Time/frame $\downarrow$ \\
ASE       & Full Model                  & \textbf{85.7}   & \textbf{0.276} & 57.9             & \textbf{29.7}   & \textbf{0.482}    & \textbf{84.6}   & 97 ms \\
          & w/o Final Optimization     & 83.8            & 0.314          & 53.3             & 23.8            & 0.502             & 83.8            & 95 ms \\
          &  w/o Re-linking                  & 85.1            & 0.316          & \textbf{58.0}   & 28.7            & 0.490             & 84.2            & \textbf{93 ms} \\
          & w/o Bearing Guard          & \textbf{85.7}   & 0.277          & 57.8             & \textbf{29.7}   & 0.485             & 84.4            & 99 ms \\
ScanNet++ & Full Model              &    \textbf{61.8}           & \textbf{0.49}               & \textbf{36.0}            & \textbf{1.9}             & \textbf{0.472}            & \textbf{61.5}                 & 113 ms \\
          & w/o Final Optimization     & 56.1            & 0.644          & 25.9             & 0.0             & 0.503   & 55.0            & 106 ms \\
          &  w/o Re-linking                  & 54.6            & 0.617          & 27.5             & 0.0             & 0.605             & 51.1            & \textbf{102 ms} \\
          & w/o Bearing Guard          & 57.9  & 0.533 & 35.9   & \textbf{1.9}    & 0.531             & 57.6   & 125 ms
\end{tblr}
\begin{tablenotes}
\footnotesize
\item[*] The variant without final optimization corresponds to the online map before end-of-sequence global refinement.
\end{tablenotes}
\end{threeparttable}
\end{table*}

\cref{tab:ablation_structural_optimization} evaluates the contributions of final global optimization, structural re-linking, and the bearing guard on ASE and ScanNet++. We denote our complete method as the full model and compare it with variants where individual components are removed. All variants use the same front-end, and we additionally report average processing time per frame.

\textbf{Final Global Optimization.}
Removing final global optimization reduces 3D IoU from 85.7\% to 83.8\% on ASE and from 61.8\% to 56.1\% on ScanNet++. Chamfer distance also increases on both datasets, indicating that final joint refinement improves the geometric consistency of incrementally reconstructed floorplans.

\textbf{Structural Re-linking.}
Without re-linking, Chamfer distance increases from 0.276\,m to 0.316\,m on ASE, while 3D IoU decreases from 61.8\% to 54.6\% on ScanNet++. Although removing re-linking slightly reduces processing time, the degradation in reconstruction accuracy is more pronounced on ScanNet++, highlighting its contribution to structural consistency.

\textbf{Bearing Guard.}
Removing the bearing guard produces nearly identical results on ASE but reduces 3D IoU from 61.8\% to 57.9\% on ScanNet++. Chamfer distance and normal recall also deteriorate, suggesting that the bearing guard can improve the robustness of structural observations in challenging real-world environments.
\section{Limitations and Future Work}
\label{sec:limitation}

Our method reconstructs room layouts online from sequential RGB observations, but several limitations remain.
First, structural line detection and association can be affected by occlusions and ambiguous boundaries, potentially influencing subsequent floorplan integration.
Second, although uncertainty-guided optimization selectively updates structural variables, revisiting historical frames and estimating posterior uncertainty introduce additional computational costs, particularly for longer sequences.
Furthermore, our evaluation primarily covers single-floor environments and uses per-room ground-truth heights for 3D evaluation.
Comparisons with prior methods also involve differences in image observations and camera pose availability.
Future work will focus on improving structural line estimation and association, as well as developing more scalable optimization for long RGB sequences.

\section{Conclusion}
\label{sec:conclusion}

We presented a floorplan-centric framework for online multi-room layout reconstruction from sequential monocular RGB observations.
Our method integrates learned structural lines and depth-derived wall observations into a shared 2D floorplan, jointly refining wall geometry, camera poses, and frame-wise depth scales through uncertainty-guided optimization.
Experiments on ASE and ScanNet++ demonstrate the feasibility of reconstructing global floorplans without pre-estimated camera poses, while ablation studies highlight the contributions of final global optimization and structural re-linking.
These results support the use of floorplans not only as reconstruction outputs but also as shared spatial representations for integrating and optimizing sequential structural observations.

{
    \small
    \bibliographystyle{ieeenat_fullname}
    \bibliography{main}
}

\clearpage
\setcounter{page}{1}
\maketitlesupplementary
\appendix

\section{Line Proposal Details}
\label{sec:supp_line_proposal}

This section provides additional implementation details of the Line Proposal Estimation introduced in Sec.~3.2 of the main paper. The objective is to extract architectural structural lines from individual RGB images and convert them into observations for floorplan-level structural optimization. Since conventional line detectors also respond to non-structural boundaries such as furniture and textures, geometric and semantic cues are incorporated to refine candidates and verify their structural validity. We describe gravity refinement, feature encoding, candidate generation and refinement, training, structural filtering, and observation construction.

\paragraph{Gravity Refinement.}
The gravity direction is initialized from the single-view estimate of GeoCalib~\cite{veicht_geocalib_2024} and refined using structural and temporal consistency. Structural gravity cues are obtained from vertical vanishing points estimated using DeepLSD line segments and from surface normals computed using MoGe-2 depth and SAM 3 wall, floor, and ceiling regions. These estimates are validated through geometric consistency checks and combined according to their uncertainties. Temporal refinement propagates gravity directions using the camera rotations provided by the tracker and incorporates consistent frame-wise observations while rejecting conflicting estimates. The resulting gravity direction determines the gravity-alignment rotation $R_{g,i}$ used to construct top-view structural observations. The learned line proposal and refinement networks use the initial per-frame GeoCalib gravity as an input cue. The gravity-alignment rotation $R_g$ in Eq.~(1) of the main paper is instantiated as $R_{g,i}$ for each frame $i$.

\paragraph{Feature Encoding and Candidate Generation.}
The line estimation module uses visual features from a frozen pretrained DINOv2 ViT-S/14~\cite{oquab2023dinov2}, together with RGB, depth, semantic segmentation, and initial gravity cues. The proposal and refinement networks use separate feature-fusion trunks with the same input modalities. The geometric input consists of ten channels encoding gravity-aligned 3D positions, surface normals computed from MoGe-2 depth~\cite{wang_moge-2_2025}, camera ray directions, and depth validity, while the semantic input contains seven class probabilities from SAM 3~\cite{carion_sam_2026}. The gravity-aligned representation is constructed using per-frame gravity estimates from GeoCalib~\cite{veicht_geocalib_2024}. Visual, geometric, and semantic features are fused at a stride of four pixels to produce the feature representation used by each network. The dense proposal network predicts class-specific line-center heatmaps and endpoint offsets, from which candidates are decoded by selecting local heatmap maxima and recovering their endpoints. These learned candidates are combined with line segments detected by DeepLSD~\cite{pautrat_deeplsd_2023}, with overlapping proposals suppressed before refinement. Candidates shorter than 16 pixels in the resized network image coordinates are discarded, and up to eight longest candidates are prioritized within each cell of an $8 \times 8$ spatial grid. Additional candidates are selected by length, retaining at most 512 per frame.

\paragraph{Candidate-wise Refinement.}
For each candidate, features are sampled at 32 uniformly spaced positions along the line segment. At each position, fused features are sampled at the line center and both sides at offsets of 4 pixels to capture local geometric and semantic context. The sampled features are aggregated through convolutional layers to predict probabilities over five classes: background, wall-wall, wall-floor, wall-ceiling, and opening. Both endpoints are corrected along the local tangential and normal directions. Visibility is also estimated at each sampled position, and consecutive samples with probabilities above 0.5 are stored as parametric intervals along the original candidate.

\paragraph{Training Details.}
The dense proposal and refinement networks are trained sequentially on 62,224 images from Structured3D~\cite{zheng_structured3d_2020}. Training targets are constructed by projecting annotated 3D structural lines into individual views and identifying their visible intervals. The proposal network is first trained using class-specific line-center heatmaps and endpoint-offset targets. Its objective combines a modified focal loss for the heatmaps and a Smooth-L1 loss for endpoint offsets, with a weight of 5 for the latter. The refinement network is then trained using line candidates generated by the frozen proposal network and DeepLSD~\cite{pautrat_deeplsd_2023}. Candidate refinement is supervised by line classification, endpoint correction, direction consistency, and visibility prediction, with corresponding loss weights of 1, 2, 0.2, and 0.5. Each network is trained for 10,000 steps using AdamW with a learning rate of $2\times10^{-4}$ and an effective batch size of 8. A 1,000-step warmup is followed by cosine learning-rate decay. Checkpoints are selected on the Structured3D validation set using class-averaged candidate coverage for the proposal network and mean structural-class candidate AP for the refinement network.

\paragraph{Structural Filtering and Semantic Verification.}
Background candidates are discarded, while vertical wall-wall and opening candidates are validated against gravity. Using the interpretation plane computed from the refined endpoints and camera intrinsics, these vertical candidates are rejected if their vertical deviation exceeds $5^\circ$ or their class probability is below 0.7. These criteria are not applied to wall-floor or wall-ceiling candidates. Duplicate lines are suppressed when their orientation difference is within $3^\circ$, perpendicular distance is within 3 pixels in the resized network image coordinates, and interval IoU is at least 0.7, retaining the higher-confidence candidate regardless of class. Additional semantic support is computed approximately every 2 pixels along each segment using bilateral sampling bands at offsets of 4--8 pixels, expanded to 8--16 and 12--24 pixels when necessary. For wall-wall candidates with wall support on both sides, separate planes are estimated when each side contains at least 20 valid depth points. A normal difference exceeding $20^\circ$ is recorded as supporting evidence for distinct wall surfaces.

\paragraph{Structural Observation Construction.}
The selected lines are converted into floorplan-level observations according to their classes. Vertical wall-wall and opening lines provide bearing observations toward corners or wall-attached landmarks by transforming their interpretation planes into gravity-aligned coordinates and extracting horizontal bearing angles. These observations constrain structural directions without specifying distances. In contrast, wall-floor and wall-ceiling lines provide complementary geometric cues for constructing and grouping wall observations. Depth-derived wall fragments are independently estimated from semantically identified wall regions by projecting valid depth points into the gravity-aligned top view and applying robust line fitting. 
Depth-derived vertical lines are additionally constructed from intersections of wall fragments fitted within the same frame. When two fragments have sufficiently distinct orientations and their intersection is consistent with the observed wall extents, the intersection defines a corner in the top view. A corresponding 3D vertical segment is constructed over their overlapping height range and reprojected into the image. Segments passing image-boundary and depth-based occlusion checks provide additional bearing observations. Unlike image-detected structural lines, these observations are derived from the intersections of depth-based wall geometry. Horizontal structural lines additionally provide wall orientation estimates, while depth samples from their semantically supported sides are used to estimate wall positions and observed extents. Line-guided observations with consistent orientation, offset, and supporting regions are grouped into common wall surfaces, providing relationships for consolidating depth-derived fragments. For each frame, the depth-derived wall fragments, structural bearing observations, and line-guided grouping relationships provide the structural components of the local structural map illustrated in Fig.~1 of the main paper. Depth-derived free-space rays and opening observations are additionally retained for subsequent room recovery. These frame-wise observations are integrated into the persistent global floorplan according to their respective geometric roles.

\section{Evaluating Structural Lines for Single-view Layout}
\label{sec:supp_svrl}

Our primary objective is online floorplan reconstruction from sequential RGB observations rather than single-view room layout estimation (SVRL). Nevertheless, our line estimation network operates on individual images and predicts architectural structural boundaries that are also relevant to SVRL. To assess the utility of these predictions for single-view layout reconstruction, we evaluate them on Structured3D~\cite{zheng_structured3d_2020} following the protocol of NonCuboidRoom~\cite{yang_learning_2022}.

\paragraph{Difference from Prior Outputs.}
NonCuboidRoom predicts, from a single image, the 3D parameters of the floor, ceiling, and wall planes together with the boundary lines between adjacent planes. These predictions are combined through geometric reasoning and plane parameter optimization to produce a per-pixel plane segmentation and depth map. In contrast, our line proposals (\cref{sec:supp_line_proposal}) consist only of lines labeled as wall-wall, wall-floor, wall-ceiling, or opening, together with their visibility, and provide no planes, regions, or depth. A conversion from lines to a plane segmentation and a depth map is therefore required for the comparison. This conversion uses only cues already available in our pipeline: depth from MoGe-2~\cite{wang_moge-2_2025}, semantic probabilities from SAM~3~\cite{carion_sam_2026}, and the gravity direction from GeoCalib~\cite{veicht_geocalib_2024}. The camera intrinsics are those of the Structured3D camera, as in NonCuboidRoom. Neither ground-truth layouts nor ground-truth depth are used during standard inference.

\paragraph{Lines to Layout.}
The conversion is rule-based and involves no training. We use the refined candidates of \cref{sec:supp_line_proposal} that are at least 16 pixels long and have a class probability of at least 0.5 (0.6 for opening). The vertical and duplicate filtering of \cref{sec:supp_line_proposal} is not applied; instead, wall-wall lines whose bearings differ by less than $1.5^\circ$ are merged. Projecting depth points into a gravity-aligned top view turns each vertical wall into a 2D line and each vertical wall-wall line into a single bearing from the camera. The lines therefore determine where walls break, while depth determines where walls are. As in NonCuboidRoom, the visible room is represented by one floor plane, one ceiling plane, and a left-to-right sequence of vertical wall planes, obtained as follows.
\begin{enumerate}
\item \textbf{Floor and ceiling heights.} Each height is the median height of the depth points labeled floor (or ceiling) by SAM~3. If the region is too small, the depth at the pixels of the wall-floor (or wall-ceiling) lines is used.
\item \textbf{Wall breaks.} The bearings of the wall-wall lines split the horizontal field of view into intervals, one wall per interval. A corner without a detected wall-wall line is recovered by splitting an interval whose wall points are better explained by two lines that differ by more than $30^\circ$.
\item \textbf{Wall positions.} In each interval, a 2D line is fitted to the top-view coordinates of the depth points labeled wall, using RANSAC with a 5\,cm inlier threshold followed by a total-least-squares refit. Neighboring walls on the same plane (within $6^\circ$ and 15\,cm) are merged, and a break within $4^\circ$ of the intersection of its two walls is moved to that intersection.
\item \textbf{Rendering.} For each pixel of the $384 \times 640$ evaluation grid, a ray is cast and the nearest intersection among the floor, the ceiling, and the wall of the pixel's bearing interval is taken, which yields the plane segmentation and the depth map.
\end{enumerate}
Placing walls by projecting the wall-floor and wall-ceiling lines onto the floor and ceiling planes was less accurate than using the depth points in our experiments, and is not used.

\paragraph{Evaluation Protocol.}
We follow the scene-level split of NonCuboidRoom, which divides Structured3D into 3000/250/250 scenes for training, validation, and testing. We use the same Structured3D-trained line proposal and refinement checkpoints as in the main experiments, without additional training or fine-tuning for SVRL. No test scene is used for training. All metrics are computed with the authors' evaluation code. IoU averages the overlap between each ground-truth plane and its matched predicted plane, pixel error (PE) is the fraction of pixels with a wrong plane label, edge error (EE) is the Chamfer distance in pixels between the predicted and ground-truth plane boundaries, and RMSE is the depth error in meters. For a direct comparison on the same images, we also run the released NonCuboidRoom model with the authors' test code.

\begin{table}[t]
    \centering
    \resizebox{\linewidth}{!}{
    \begin{threeparttable}
        \begin{tabular}{lcccc}
            \toprule
            Method & IoU (\%) $\uparrow$ & PE (\%) $\downarrow$ & EE $\downarrow$ & RMSE $\downarrow$ \\
            \midrule
            RaC\tnote{$\dagger$}~\cite{stekovic_general_2020} & 76.29 & 8.07 & 7.19 & 0.346 \\
            Planar R-CNN\tnote{$\dagger$}~\cite{howard-jenkins_thinking_2018} & 79.64 & 7.04 & 6.58 & 0.401 \\
            NonCuboidRoom\tnote{$\dagger$}~\cite{yang_learning_2022} & 81.40 & 5.87 & 5.78 & 0.291 \\
            NonCuboidRoom\tnote{$\ddagger$}~\cite{yang_learning_2022} & 78.64 & 7.10 & 7.44 & 0.336 \\
            \midrule
            Ours (lines $\rightarrow$ layout) & 67.72 & 12.76 & 11.96 & 0.813 \\
            \bottomrule
        \end{tabular}
        \begin{tablenotes}[flushleft]
            \footnotesize
            \item[$\dagger$] Results reported in~\cite{yang_learning_2022}.
            \item[$\ddagger$] Results reproduced using the released model and the authors' evaluation code.
        \end{tablenotes}
        \caption{Single-view room layout estimation on the Structured3D test set.}
        \label{tab:supp_svrl}
    \end{threeparttable}
    }
\end{table}

\paragraph{Results.}
As shown in \cref{tab:supp_svrl}, the layouts converted from our structural lines can be evaluated using the standard SVRL protocol, although their accuracy is lower than that of NonCuboidRoom. Unlike NonCuboidRoom, which is specifically designed and trained for complete single-view layout reconstruction, our network estimates structural lines for subsequent multi-view integration. Accordingly, this experiment evaluates the utility of our structural line representation for single-view reconstruction rather than comparing two SVRL-specialized methods. Moreover, our online framework integrates structural observations across multiple views, allowing incomplete or inaccurate observations from individual frames to be complemented by subsequent observations. Such temporal integration is not reflected in the present SVRL evaluation.

To analyze the performance gap, we conducted oracle experiments on 300 randomly selected test images. The baseline IoU of 66.5 on this subset differs from the IoU of 67.72 reported in \cref{tab:supp_svrl}, which is measured over the full evaluation set. Rendering the ground-truth planes using our layout representation achieves an IoU of 93.4, indicating that the representation can accommodate most target layouts under oracle geometry. Replacing the estimated wall breaks with ground-truth breaks increases IoU from 66.5 to 76.2, while additionally using ground-truth floor and ceiling heights improves it to 80.3. These results indicate that both wall-break localization and depth-based geometry estimation contribute to the remaining error. In particular, RMSE remains 0.59\,m even with ground-truth breaks and heights, highlighting the sensitivity of wall position estimation to monocular depth.

\begin{figure*}[t]
\centering
\includegraphics[width=\textwidth]{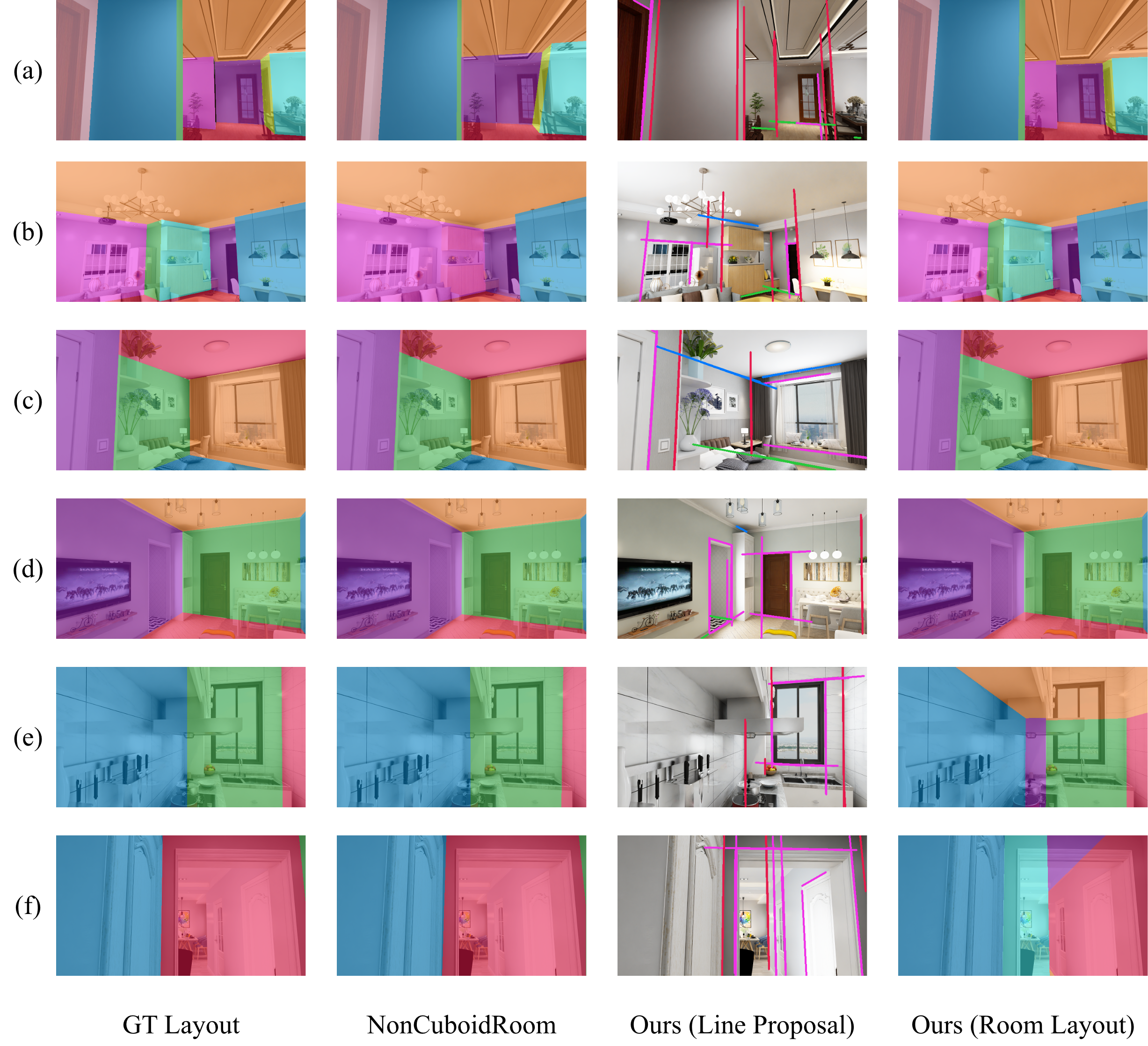}
\caption{Qualitative comparison of single-view room layout reconstruction on Structured3D. From left to right: ground-truth layout, NonCuboidRoom prediction, our structural line proposals overlaid on the input image, and the room layout reconstructed from our lines. (a)--(b) show examples where our layouts more closely match the ground-truth plane arrangement, while (c)--(d) show comparable results. In (e)--(f), ambiguous structural cues from nearby objects and occlusions lead to plausible but ground-truth-inconsistent layouts.}
\label{fig:supp_svrl_qualitative}
\end{figure*}

Qualitative comparisons in \cref{fig:supp_svrl_qualitative} show the predicted structural lines and their converted room layouts alongside the ground truth and NonCuboidRoom predictions. In (a)--(b), our reconstructed layouts more closely follow the ground-truth plane arrangement, while (c)--(d) show comparable results. In (e)--(f), our predictions deviate from the ground truth but remain visually plausible given the ambiguous structural evidence caused by nearby objects and occlusions. These examples illustrate the limitations of inferring complete layouts from individual views and motivate the integration of structural observations across multiple frames. In addition, the Structured3D ground truth treats doorways and large openings as part of the wall plane, whereas our depth and lines may describe the space behind them. Such views can be penalized by the metrics even when the estimated layout reflects the visible scene geometry.
\section{Floorplan-level Structural Optimization Details}
\label{sec:supp_structural_optimization}

This section provides additional implementation details of the Floorplan-level Structural Optimization introduced in Sec.~3.3 of the main paper. Our framework incrementally associates frame-wise structural observations with a global floorplan and jointly refines wall geometry, camera poses, and frame-wise depth scales. Structural observations are managed according to their geometric consistency and accumulated support, while posterior uncertainty determines which variables are updated during incremental optimization. We describe structural association and consolidation, re-linking, joint optimization, uncertainty-guided updates, and final global refinement.

\paragraph{Structural Association and Wall Consolidation.}
Local wall fragments are transformed into global floorplan coordinates using predicted camera poses and frame-wise depth scales. Correspondences are determined by geometric consistency in orientation, perpendicular distance, and observed intervals. Each observation is assigned to the minimum-cost valid wall, while ambiguous associations are deferred when the second-best cost is within 1.5 times the best cost. Active walls are considered before provisional candidates, and unmatched observations initialize new provisional walls. Fragments belonging to the same line-guided group within a frame may share a candidate. A provisional wall becomes active after consistent support from a second frame, ensuring that wall parameters are introduced into joint optimization only after cross-frame support is established. Active walls are consolidated according to orientation, offset, and interval consistency, using thresholds of $5^\circ$, $0.15U$, and $0.3U$, respectively, where $U$ denotes a scene-dependent length normalization scale computed from depth-derived wall observations. Accepted merges are applied to the global wall representation, and the resulting correspondences remain fixed within each optimization step.

\paragraph{Structural Re-linking.}
When no valid adjacent-frame or relocalization constraint provides a pose relative to the global map, an independent local map is initialized. Unlike the frame-wise local structural map, this local map accumulates camera poses and structural observations across multiple frames and performs structural optimization in its own coordinate system. Relative camera pose and loop constraints are obtained from geometrically verified feature correspondences provided by the SuperPoint--LightGlue tracker. Once a valid relative-pose constraint connects the local and global maps, their relative rotation, translation, and depth-scale ratio determine a planar similarity transformation in $\mathrm{Sim}(2)$. The transformation is applied to the local camera poses, wall geometry, and structural landmarks before transferring them to the global map. Transferred walls are checked for merging, followed by optimization of the connected observations. Local maps without valid connections remain separate. The Structural Re-linking ablation in Table~2 of the main paper disables this integration of independently initialized local maps.

\paragraph{Joint Structural Optimization.}
The global floorplan follows the state representation of Sec.~3.3.2. Each frame is parameterized by its planar heading $\theta_i$, translation $\mathbf{t}_i$, and log-depth scale $\lambda_i$, while each active wall is represented by its normal orientation $\alpha_j$ and offset $d_j$. Wall-attached landmarks are parameterized by tangential positions $u_k$, yielding the joint state $\mathcal{X}=\{(\theta_i,\mathbf{t}_i,\lambda_i)_i,(\alpha_j,d_j)_j,(u_k)_k\}$. For a landmark $k$ attached to wall $j$, its position is $\mathbf{p}_k=d_j\mathbf{n}(\alpha_j)+u_k\boldsymbol{\tau}(\alpha_j)$, where $\boldsymbol{\tau}(\alpha_j)$ denotes the wall tangent.

The wall alignment residuals of Eq.~(2) constrain the orientations and offsets of associated walls, while the bearing residuals of Eq.~(3) constrain directions toward wall intersections and wall-attached landmarks. Relative camera pose and depth-scale measurements additionally constrain the relationships between frames. These residuals are combined in the robust nonlinear objective of Eq.~(4), with Huber kernels for wall and bearing observations and Cauchy kernels for relative-motion and scale constraints. A weak Atlanta-world prior regularizes wall orientations toward supported dominant directions without enforcing a single orthogonal direction pair. The resulting objective is optimized using IRLS with sparse Levenberg--Marquardt optimization. Frame-wise log-depth scales are regularized with a prior of standard deviation $\sigma_s=0.3$.

\paragraph{Uncertainty-guided Incremental Updates.}
To avoid optimizing all accumulated variables at every frame, the optimization scope is selected according to structural associations and posterior uncertainty. Active walls are classified as mature when their posterior orientation and offset standard deviations satisfy $\sigma_\alpha\leq1.15^\circ$ and $\sigma_d\leq0.015$, respectively, with the offset threshold expressed in the native map coordinates. These uncertainties are estimated from the information matrix of the active optimization problem. During regular updates, the current frame and previous frames observing associated immature walls are jointly optimized, while mature wall parameters remain fixed. Boundary frames connecting the selected subproblem to observations outside the free set are also held fixed. This follows the free-frame selection strategy of Eq.~(5) in the main paper.

When a wall merge is accepted or a new loop constraint is introduced, the free set is expanded to include previous frames observing the affected walls, and their wall parameters are released. If an optimized camera pose changes beyond its posterior rotational or translational uncertainty, additional frames observing walls connected to that camera are incorporated, and optimization continues from the updated state. Posterior uncertainties are recomputed for the variables included in the active problem and reused for subsequent wall maturity and scope selection. This adaptive procedure limits regular updates to structurally connected variables while allowing broader refinement after significant structural events.

\paragraph{Structural Bearing Factors.}
Vertical structural lines provide bearing constraints toward corners defined by wall intersections or landmarks attached to walls. Their correspondences are established outside optimization and remain fixed within each optimization step. Corner positions are determined by intersecting their associated wall lines, whereas wall-attached landmarks are optimized along their supporting walls. A corner bearing factor is included only when the angle between its associated wall directions is at least $15^\circ$. Valid bearing residuals contribute directly to the nonlinear joint optimization together with depth-derived wall alignment and relative camera pose constraints.

\paragraph{Bearing Guard.}
To avoid numerically unstable bearing constraints, the Bearing Guard excludes a bearing residual from the current IRLS iteration when the distance between its structural target and observing camera is below $10^{-3}U$. This check is applied to both corner and wall-attached landmark bearings. The Bearing Guard ablation in Table~2 of the main paper disables this camera-to-target distance check while retaining the other geometric validity conditions.

\paragraph{Final Global Refinement and Room Recovery.}
After processing the complete sequence, a final global optimization jointly refines the accumulated camera poses, frame-wise depth scales, and active wall parameters using the same nonlinear objective. Unlike regular incremental updates, mature wall parameters are not frozen during this final refinement. Both the online floorplan before final optimization and the globally refined floorplan are retained for evaluation.

Room candidates are constructed from the reconstructed wall geometry and free-space regions inferred from camera trajectories and depth-derived rays. When a reliable dominant orthogonal direction pair is available, wall lines consistent with these directions are used to regularize the room polygon boundaries. Nearby and overlapping wall lines with compatible orientations are consolidated, and the resulting polygons are checked for geometric validity and overlap. Opening observations are subsequently associated with neighboring rooms to recover spatial connectivity. For 3D evaluation, the recovered polygons are extruded using per-room ground-truth heights as described in Sec.~4.2 of the main paper.

\section{Additional Results and Limitations}

\begin{figure*}
    \centering
    \includegraphics[width=\linewidth]{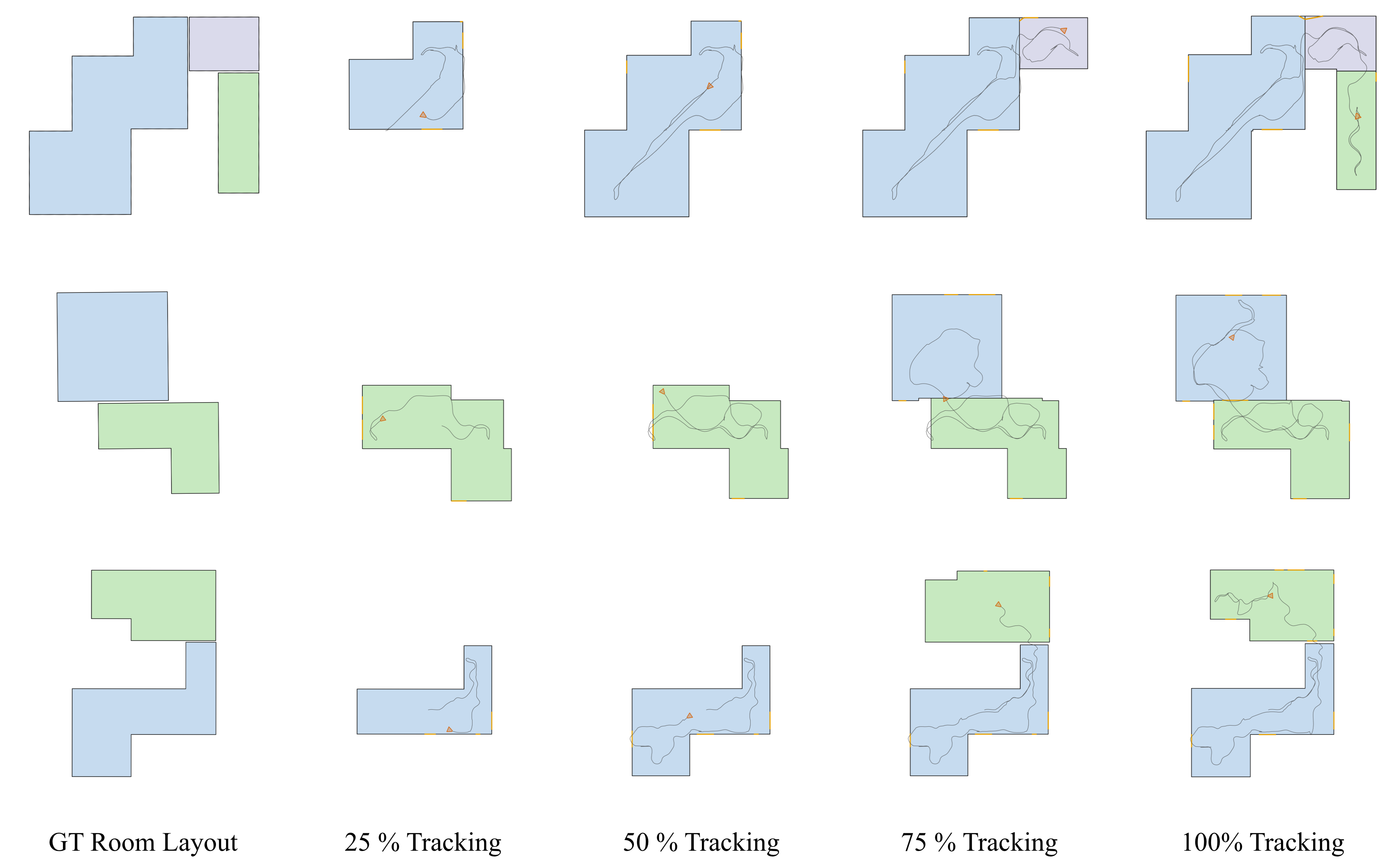}
    \caption{Additional qualitative results of incremental room layout reconstruction on three indoor scenes from the ASE dataset~\cite{avetisyan_scenescript_2024}. Ground-truth layouts and reconstructions at 25\%, 50\%, 75\%, and 100\% tracking progress are shown.}
    \label{fig:supp_ase_result}
\end{figure*}

\begin{figure*}
    \centering
    \includegraphics[width=\linewidth]{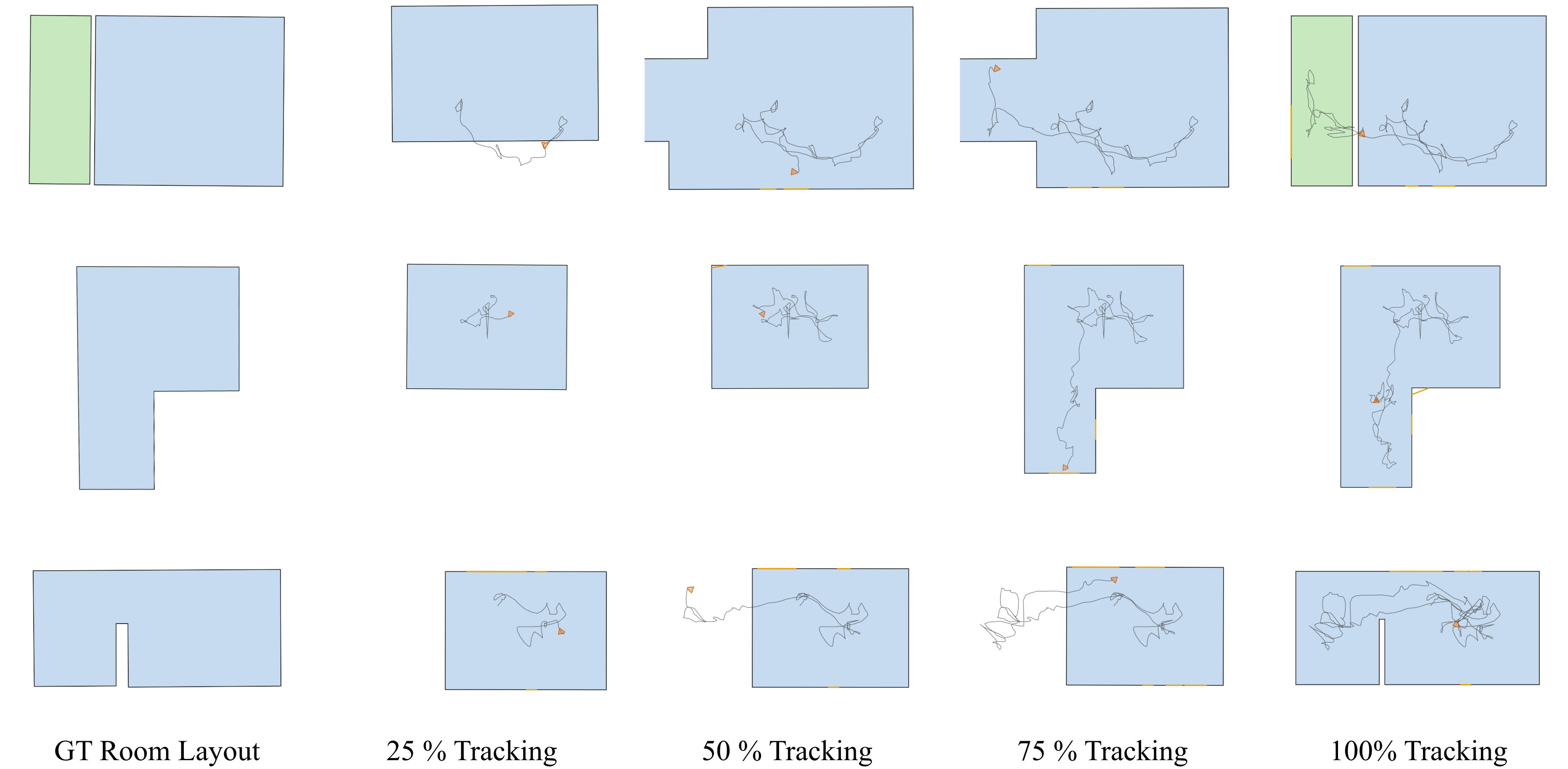}
    \caption{Additional qualitative results of incremental room layout reconstruction on three real-world indoor scenes from the ScanNet++ dataset~\cite{yeshwanth_scannet_2023}. Ground-truth layouts and reconstructions at 25\%, 50\%, 75\%, and 100\% tracking progress are shown.}

    \label{fig:supp_scannetpp_result}
\end{figure*}

\paragraph{Additional Qualitative Results.}
Additional qualitative results of incremental room layout reconstruction on the ASE~\cite{avetisyan_scenescript_2024} and ScanNet++~\cite{yeshwanth_scannet_2023} datasets are provided in \cref{fig:supp_ase_result,fig:supp_scannetpp_result}. The proposed method incrementally reconstructs various indoor layouts, including rectangular rooms, complex non-cuboid rooms, and multi-room environments. As new regions are observed, existing room boundaries are refined, and the spatial coverage of the reconstructed floorplan expands. These results illustrate the incremental reconstruction process across diverse room configurations in both synthetic and real-world indoor environments.

\paragraph{Limitations.}
Reflective and transparent surfaces may produce inaccurate depth and structural line observations, resulting in spurious walls in the global floorplan. In addition, missed loop closures may lead to accumulated camera pose errors that prevent redundant wall segments from being merged.

\end{document}